%% file: main.tex
\documentclass[10pt,twocolumn,letterpaper]{article}

\usepackage{cvpr}              
\usepackage{url}
\usepackage{graphicx}
\usepackage{booktabs}
\usepackage{multirow}
\usepackage{tcolorbox}
\definecolor{promptbg}{RGB}{245,245,245}
\definecolor{promptframe}{RGB}{60,60,60}
\usepackage{algorithm}
\usepackage{algpseudocode}
\usepackage{amsmath}
\tcbuselibrary{breakable}
\usepackage[accsupp]{axessibility}

\input{preamble}
\definecolor{cvprblue}{rgb}{0.21,0.49,0.74}
\usepackage[pagebackref,breaklinks,colorlinks,allcolors=cvprblue]{hyperref}

\def\confName{CVPR}
\def\confYear{2027}

\title{SpatialNav: Revisit-Aware Spatial Exploration with Active Viewpoint Generation for Zero-Shot Object Navigation}

\author{
\textbf{Jingzhi Huang}\textsuperscript{1} \hspace{1.5em}
\textbf{Junkai Huang}\textsuperscript{2} \hspace{1.5em}
\textbf{Yuhang Peng}\textsuperscript{3} \hspace{1.5em}
\textbf{Keyu Mu}\textsuperscript{4} \hspace{1.5em}
\textbf{Hailong Huang}\textsuperscript{1} \and
\textbf{Haoyang Yang}\textsuperscript{1} \hspace{1.5em}
\textbf{Renbo Luo}\textsuperscript{5} \hspace{1.5em}
\textbf{Haoang Li}\textsuperscript{4} \hspace{1.5em}
\textbf{Yi Wang}\textsuperscript{1}\textsuperscript{\dag} \\[1.5ex]
\textsuperscript{1}Hong Kong Polytechnic University \quad
\textsuperscript{2}Institute of Automation, Chinese Academy of Sciences \\
\textsuperscript{3}DeepRobotics \quad
\textsuperscript{4}Hong Kong University of Science and Technology (Guangzhou) \\
\textsuperscript{5}Guangzhou University \\[1ex]
\texttt{jingzhi.huang@connect.polyu.hk}\\
\textsuperscript{\dag}Corresponding author \\
}

\begin{document}
\maketitle
\input{sec/0_abstract}    
\input{sec/1_intro}

\input{sec/2_related_work}
\input{sec/3_method}
\input{sec/4_experiment}

\input{sec/5_conclusion}
{
    \small
    \bibliographystyle{ieeenat_fullname}
    \bibliography{main}
}


\end{document}

%% file: preamble.tex
\usepackage{cuted} 

\usepackage{currfile} 

\usepackage{caption} 

%% file: sec/0_abstract.tex
\begin{abstract}
Zero-shot Object Navigation (ZSON) requires an agent to locate target objects in unseen environments without task-specific training. Recent advances in vision-language model (VLM) and large language model (LLM) have enabled open-vocabulary perception and semantic reasoning, motivating a growing body of work on hierarchical semantic memory maps and semantics-driven exploration. Despite their progress, existing approaches exhibit two common limitations: First, their exploration decisions depend heavily on semantic scores that can be  misleading. Second, waypoint-centric navigation often treats movement toward a waypoint as a passive process, overlooking informative observations available along the trajectory.
We introduce SpatialNav, a spatially grounded navigation framework comprising two components: (1) a revisit-aware exploration policy that selects waypoints for exploring unseen regions and revisiting previously observed ones based on a Spatial Exploration Score Map, without relying on additional VLMs or LLMs, and (2) an active viewpoint generation policy that balances expected spatial information gain against observation cost to determine when and in which direction the agent should look along its navigation trajectory. SpatialNav achieves state-of-the-art performance on both the HM3D and MP3D benchmarks, outperforming the strongest baseline for each metric by 4.7 and 2.7 percentage points in SR and SPL on HM3D and by 4.4 and 0.5 percentage points on MP3D, respectively. Ablation studies verify the contribution of each component, while real-world experiments on a Unitree Go2 quadruped robot demonstrate effective transfer from sim2real.
\end{abstract}

%% file: sec/1_intro.tex
\section{Introduction}
\label{sec:intro}
Zero-shot object navigation (ZSON) requires an embodied agent to locate and reach a target object specified by a category name or natural-language description in an unseen environment, without task-specific navigation training ~\cite{Openfmnav,Vlfm}. Compared with approaches that learn task-specific navigation policies or exploration functions ~\cite{train3,train1,train2}, zero-shot methods reuse knowledge from pretrained models, reducing the need for task-specific data collection and training and facilitating deployment in unfamiliar environments. The central challenge is to determine where to search and how to acquire informative observations under a limited action budget.

Recent advances in pretrained vision-language models (VLMs) ~\cite{Blip-2,Clip} and large language models (LLMs) have enabled open-vocabulary perception and semantic reasoning for ZSON. Existing methods organize observations into semantic value maps ~\cite{Openfmnav,Vlfm}, probabilistic semantic maps ~\cite{busch2025onemap}, voxel-based belief maps ~\cite{Beliefmapnav}, and scene graphs ~\cite{Sg-nav,yin2025unigoal}, while GAMap ~\cite{yuan2024gamap} incorporates geometric and affordance cues to guide exploration. For navigation decisions, methods exploit commonsense knowledge to prioritize frontiers ~\cite{L3mvn,Esc}, use topology and relational semantics for search planning ~\cite{SEEK,wu2024voronav}, adapt between semantic and geometric exploration ~\cite{Apexnav}, or employ LLM reasoning and world models ~\cite{Cognav,nie2025wmnav}. More recent approaches maintain persistent semantic memory for revisitation ~\cite{niu2026ssmgnav}, retrieve geometric-semantic experience from previous trajectories ~\cite{wang2026trajrag}, and actively acquire observations to consolidate target evidence ~\cite{liu2026aecnav}. These developments extend ZSON from semantic guidance toward richer spatial representations, memory reuse, and active search.

Despite this progress, two practical limitations remain in many navigation pipelines. First, exploration decisions can still depend heavily on semantic scores that are misleading. Second, selecting a promising waypoint does not ensure that informative views are acquired while moving toward it, particularly when observation timing and viewing direction are not explicitly optimized. For example, when searching for a toilet, an agent may assign a low relevance score to a partially observed bathroom and leave before obtaining a clear view, while an irrelevant region with a high score attracts further exploration. Second, movement toward a selected waypoint is often treated as a passive process, overlooking informative observations available along the trajectory. An agent may pass a doorway while facing forward and miss a target that a brief turn could reveal. To address these limitations, we introduce SpatialNav, a spatially grounded navigation framework comprising two components. A revisit-aware exploration policy uses a Spatial Exploration Score Map (SESM) to select waypoints for exploring unseen regions and revisiting previously observed ones, without additional VLM or LLM calls for exploration decisions. An active viewpoint generation policy balances expected spatial information gain against observation cost to determine when and in which direction the agent should look during navigation.

Our contributions are threefold:
\begin{itemize}
    \item We propose a revisit-aware exploration policy based on a Spatial Exploration Score Map that represents how sufficiently regions have been observed. By using this spatial representation to select waypoints across unseen and previously observed regions, the policy supports exploration and revisitation without relying on potentially misleading semantic scores or additional VLM/LLM reasoning for waypoint selection.
    \item We introduce an active viewpoint generation policy that determines observation timing and viewing direction by balancing expected spatial information gain against observation cost. This policy enables the agent to acquire informative views during waypoint execution, addressing missed observation opportunities along the navigation trajectory.
    \item We demonstrate state-of-the-art performance on HM3D and MP3D, with ablation studies validating the contribution of each component. Experiments on a Unitree Go2 quadruped robot further demonstrate effective transfer to real-world object navigation.
\end{itemize}

%% file: sec/2_related_work.tex
\section{Related Works}
\textbf{Object Navigation.} Object navigation refers to the task of guiding a robot to search for a given target object within an unknown environment. The dominant strategies can generally be divided into two primary categories: the first group includes training-dependent methods, such as reinforcement learning and imitation learning, which necessitate extensive training using task-specific datasets\cite{train1, train2, train3, train4, train5}. The second category includes zero-shot methods\cite{Openfmnav,Cl-cotnav,SemNav,Vln-game,Loc-zson,L-ZSON,Esc}, which leverage pre-trained models like VLM\cite{Blip-2,Clip} or LLM to enable the robot to exhibit strong adaptability in unseen environments. These methods commonly utilize LLM as decision-maker. However, they often neglect to consider the robot's strategy. Therefore, our zero-shot approach incorporates an LLM role-playing strategy, allowing the robot to take different actions depending on its current strategy, thus improving the decision-making process in dynamic and varied contexts.
\paragraph{Map Representations for Object Navigation.}
Map-based object navigation relies on persistent spatial representations to aggregate partial observations and support long-horizon search. Early approaches commonly employ top-down metric-semantic maps, as exemplified by SemExp~\cite{SemExp}, which projects semantic observations into a spatial map for goal-oriented exploration. Recent zero-shot methods replace closed-set semantic labels with knowledge from vision-language foundation models. VLFM~\cite{Vlfm} accumulates target-conditioned relevance in a frontier value map, OpenFMNav~\cite{Openfmnav} constructs open-vocabulary semantic score maps, GAMap~\cite{yuan2024gamap} incorporates multi-scale geometric and affordance cues, and OneMap~\cite{busch2025onemap} maintains a real-time open-vocabulary map for multi-object navigation. These dense representations support efficient frontier evaluation, but their map values are primarily designed to encode semantic similarity or target likelihood and can therefore inherit noise from foundation-model predictions.

Beyond dense 2D grids, RIM~\cite{RIM} summarizes navigation history with recursive implicit maps, while 3D-Mem~\cite{3D-mem} maintains 3D scene memory for embodied exploration and reasoning. Structured representations further preserve explicit geometry and relationships: SG-Nav~\cite{Sg-nav} organizes detected objects and their relations into an online 3D scene graph, BeliefMapNav~\cite{Beliefmapnav} maintains voxel-wise target beliefs for sequential planning, and 3DGSNav~\cite{3DGSNav} employs active 3D Gaussian splatting to facilitate vision-language reasoning. Although these representations capture semantic relevance, geometry, uncertainty, or object relations, they do not explicitly quantify whether each region has been visually observed with sufficient confidence. In contrast, our Spatial Exploration Score Map (SESM) is target-agnostic and directly models spatial observation sufficiency using viewing geometry, distance, segmentation support, and observation frequency. It therefore provides a unified representation for discovering under-observed regions, revisiting historical locations, and selecting active viewpoints along a navigation path.

%% file: sec/3_method.tex
\section{Method}
\begin{figure*}[t]
    \centering
    \includegraphics[width=0.85\textwidth]{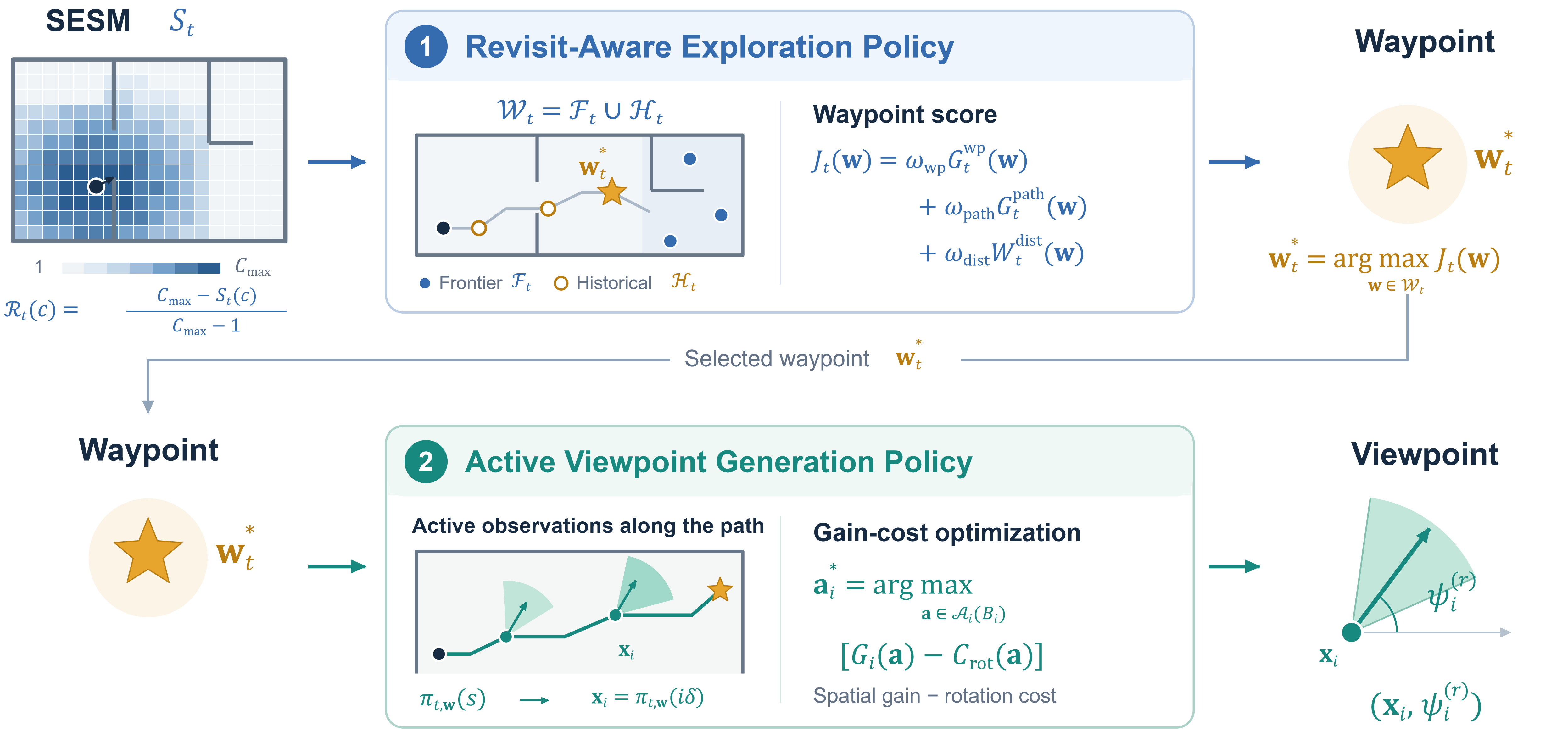}
    \caption{\textbf{SpatialNav pipeline:}
our framework consists of spatial observation modeling, revisit-aware waypoint selection, and active viewpoint generation. These components jointly guide the robot toward under-observed regions while balancing exploration gain and navigation cost.
    }
    \label{fig:1}
\end{figure*}

\subsection{Task Definition}
We formulate Object Navigation task, the robot needs to locate target objects in unfamiliar environments it has never encountered before. The target object $c$ is provided as a free-form linguistic description. At each discrete time step $t$, the agent perceives the environment through an RGB-D sensor. Concurrently, the agent tracks its relative strategy $s_t = (x_t, r_t)$ via on-board odometry, representing its position $x_t \in \mathbb{R}^3$ and orientation $r_t \in SO(3)$. The agent's decision-making framework must select a discrete action $a_t$ from the action space $\mathcal{A}$: = \{\text{MOVE\_FORWARD}, \text{TURN\_LEFT}, \text{TURN\_RIGHT}, \text{LOOK\_UP}, \text{LOOK\_DOWN}, \text{STOP}\}. The locomotion is executed in fixed increments (e.g., $0.25$m for translation and $30^\circ$ for rotation). An episode is deemed a success if the agent issues a $\text{STOP}$ command within a proximity threshold of $0.1$m from the target object, without exceeding a maximum budget of $500$ steps.
\subsection{Motivation}
\textbf{Observation.}
Since VLFM\cite{Vlfm}, a common paradigm has emerged in ZSON: constructing a map of the environment and designing a policy to search for the target object, with VLMs or LLMs involved in one or more stages of the pipeline. This paradigm raises two fundamental questions: Are semantic relevance signals truly necessary beyond target recognition in ZSON? Apart from the target detector, must general-purpose foundation models participate in the navigation pipeline? To investigate these questions, we first examine the reliability of semantic signals produced by VLMs. We further randomly sample 1,000 successful episodes and evaluate all their RGB observations. Only 24.3\% of the semantic scores are consistent with the actual visual contents. These results suggest that semantic relevance scores can be unreliable in ZSON and may mislead the agent into assigning high exploration value to regions that contain little useful information.

\textbf{Insight.}
These observations motivate us to reconsider whether general-purpose
foundation models are necessary for exploration.
We instead ask:
\textbf{What information can be reliably extracted from sensory observations
and explicitly modeled?}
Our answer is spatial information.
Semantic predictions can be  misleading, whereas spatial quantities
can be  systematically modeled.

Our central insight is that
\textbf{failing to find an object is often not a failure of recognition, but
a failure of observation}: the agent has not sufficiently exposed the search
space to its perception system.
To verify this hypothesis, we analyze 12{,}867 failed episodes.
We find that 81.3\% of the failures are attributable to insufficient spatial
observation, where the agent either misses the target or incorrectly assumes
that a region has been adequately observed without ever obtaining a clear
view of the target.
In contrast, only 18.7\% of the failures result from the target detector being
unable to recognize the target category.

\subsection{Framework Overview}
As illustrated in Fig.~\ref{fig:1}, our object navigation framework
integrates spatial observation modeling, revisit-aware exploration,
and active viewpoint generation. During navigation, the robot
maintains a Spatial Exploration Score Map
(Sec.~\ref{sec:spatial_score_map}) that combines distance-aware FOV
confidence, segmentation support, and observation frequency to
quantify how sufficiently each region has been observed.
Building on this representation, the Revisit-Aware Exploration
Policy (Sec.~\ref{sec:revisit_policy}) selects navigation waypoints
from frontier points and historical positions by jointly considering
destination gain, en-route exploration gain, and travel efficiency.
Given the selected waypoint, the Active Viewpoint Generation Policy
(Sec.~\ref{sec:active_viewpoint_generation}) identifies promising
observation positions along the planned path and optimizes rotation
sequences by balancing predicted spatial gain against  cost.

\subsection{Spatial Exploration Score Map}
\label{sec:spatial_score_map}

To explicitly represent how sufficiently each part of the environment has
been observed, we construct a Spatial Exploration Score Map (SESM).
Unlike semantic value maps that estimate the likelihood of finding the target,
the SESM is independent of target semantics and only measures spatial
observation confidence.

Specifically, we maintain a top-down 2D grid map
$\mathcal{S}_t \in [1,C_{\max}]^{H_m \times W_m}$ that is spatially aligned
with the occupancy map. Each cell $c$ corresponds to a square region in the
environment. All unexplored cells are initialized as
$
    \mathcal{S}_0(c)=1,
    \qquad
    n_0(c)=0,
$
where $n_t(c)$ denotes the number of times cell $c$ has been observed.
Newly discovered cells are initialized in the same manner. A higher
$\mathcal{S}_t(c)$ indicates that the corresponding region has been observed
with greater spatial confidence. Occupied and invalid cells are excluded
from score computation.

\paragraph{Distance-aware FOV confidence.}
Observations near the camera's optical axis generally provide stronger
spatial evidence than those near the boundary of the field of view (FOV).
Following the angular confidence weighting in
VLFM~\cite{Vlfm}, we introduce a distance-aware FOV confidence
that jointly considers the viewing angle and observation distance.

Let $\mathbf{p}_t$ and $\phi_t$ denote the position and heading of the agent
at time step $t$, respectively. For a grid cell $c$ with center position
$\mathbf{p}(c)$, we calculate its distance from the agent as
$
    d_t(c)
    =
    \left\|
        \mathbf{p}(c)-\mathbf{p}_t
    \right\|_2.
$The relative angle is
\begin{equation}
    \theta_t(c)
    =
    \operatorname{wrap}
    \left(
        \operatorname{atan2}
        \left(
            p_y(c)-p_{t,y},
            p_x(c)-p_{t,x}
        \right)
        -
        \phi_t
    \right),
\end{equation}
where $\operatorname{wrap}(\cdot)$ maps the angle to $[-\pi,\pi)$.

The distance-aware FOV confidence is then computed as
\begin{equation}
q_t(c)
=
\begin{cases}
\displaystyle
\exp\left(-\lambda d_t(c)\right)
\cos^2\left(
    \frac{\pi}{2}
    \frac{|\theta_t(c)|}{\theta_{\mathrm{fov}}/2}
\right),
& c\in\mathcal{V}_t, \\[7pt]
0,
& \text{otherwise},
\end{cases}
\label{eq:fov_confidence}
\end{equation}
where $\theta_{\mathrm{fov}}$ denotes the horizontal camera FOV,
$\lambda>0$ controls the distance decay, and $\mathcal{V}_t$ is the set of
cells supported by valid observations in the current FOV.
Consequently, $q_t(c)\in[0,1]$ is highest for nearby, centrally viewed cells and decreases with distance and angular deviation.

\paragraph{Segmentation-aware spatial support.}
Given the current RGB observation
$I_t\in\mathbb{R}^{H\times W\times 3}$, we apply
Mobile-SAM~\cite{zhang2023faster} in automatic mask generation mode without
category-specific or textual prompts. Let
$\{\mathcal{M}_t^k\}_{k=1}^{K_t}$ denote the resulting segmentation masks.
For each mask $\mathcal{M}_t^k$, we calculate its normalized image area as
$
    \gamma_t^k
    =
    \frac{|\mathcal{M}_t^k|}{HW},
    \qquad
    \gamma_t^k\in(0,1],
\label{eq:mask_area}
$
where $|\mathcal{M}_t^k|$ denotes the number of pixels covered by the mask.
A segment occupying a larger proportion of the observation therefore
provides stronger spatial support.

Using the depth observation $D_t$, camera intrinsics, and agent pose, we
project each valid mask onto the ground-plane map:
\begin{equation}
    \mathcal{C}_t^k
    =
    \left\{
        \Pi_t\bigl(u,D_t(u)\bigr)
        \;\middle|\;
        u\in\mathcal{M}_t^k,\ D_t(u)>0
    \right\},
\label{eq:mask_projection}
\end{equation}
where $\Pi_t(\cdot)$ denotes the image-to-map projection and
$\mathcal{C}_t^k$ is the set of grid cells covered by the projected mask.

Because automatically generated masks may overlap, a cell can be supported
by multiple masks. We assign the largest mask-area weight to each cell:
\begin{equation}
\gamma_t(c)
=
\begin{cases}
\displaystyle
\max_{k:\,c\in\mathcal{C}_t^k}\gamma_t^k,
& \exists k \text{ such that } c\in\mathcal{C}_t^k, \\[5pt]
0,
& \text{otherwise}.
\end{cases}
\label{eq:cell_mask_weight}
\end{equation}

\paragraph{Spatial score update.}
For each currently visible cell, we first update its observation count:
\begin{equation}
    n_t(c)
    =
    n_{t-1}(c)
    +
    \mathbb{I}\left[c\in\mathcal{V}_t\right],
\label{eq:observation_count}
\end{equation}
where $\mathbb{I}[\cdot]$ denotes the indicator function.

To prevent frequently observed cells from dominating the map, we model the
contribution of repeated observations using a logarithmic increment:
\begin{equation}
\begin{aligned}
    \Delta_t^{\log}(c)
    &=
    \log\left(1+n_t(c)\right)
    -
    \log\left(1+n_{t-1}(c)\right)
    \\
    &=
    \log\left(
        \frac{1+n_t(c)}
             {1+n_{t-1}(c)}
    \right).
\end{aligned}
\label{eq:log_observation_increment}
\end{equation}
This formulation assigns a larger contribution to the first few observations
and progressively reduces the additional contribution of repeated
observations.

The spatial exploration score is updated by jointly considering the previous
score, segmentation support, FOV confidence, and observation frequency:
\begin{equation}
\begin{aligned}
\mathcal{S}_t(c)
={}&
\min\Bigl\{C_{\max},
&\\
\mathcal{S}_{t-1}(c)
\bigl[
    1+\alpha\,\gamma_t(c)\,q_t(c)
\bigr]
&
+\beta\,\Delta_t^{\log}(c)
\Bigr\}.
\end{aligned}
\label{eq:sesm_update}
\end{equation}

where $\alpha\in(0,1)$ controls the contribution of the current spatial
observation, $\beta\in(0,0.5)$ controls the contribution of repeated
observations, and $C_{\max}>1$ prevents the score from growing without bound.

The term
$\alpha\gamma_t(c)q_t(c)\mathcal{S}_{t-1}(c)$ assigns larger score updates
to cells supported by large visual segments and observed from close and
central viewpoints. In contrast, the logarithmic term provides diminishing
returns for repeated observations. After a cell has been observed $N$ times,
the accumulated contribution of the observation-frequency term is $
    \sum_{t=1}^{N}
    \beta\Delta_t^{\log}(c)
    =
    \beta\log(1+N).
$
We further define the residual exploration demand as
\begin{equation}
    \mathcal{R}_t(c)
    =
    1-
    \frac{\mathcal{S}_t(c)-1}{C_{\max}-1}
    =
    \frac{C_{\max}-\mathcal{S}_t(c)}
         {C_{\max}-1}.
\label{eq:residual_exploration}
\end{equation}
An unexplored cell therefore has $\mathcal{R}_t(c)=1$, while a sufficiently
observed cell approaching $C_{\max}$ has
$\mathcal{R}_t(c)\rightarrow 0$.

\subsection{Revisit-Aware Exploration Policy}
\label{sec:revisit_policy}

To jointly explore unknown regions and revisit insufficiently observed
areas, we consider two types of candidate waypoints: frontier points and
historical waypoints. Frontier points are extracted from the accumulated
visibility map and navigability map maintained by
VLFM~\cite{Vlfm}, representing boundaries between explored
and unexplored regions. Historical waypoints are recorded along the
agent's trajectory every $g$ steps :
$
    \mathcal{H}_t
    =
    \left\{
        \mathbf{p}_{jg}
        \;\middle|\;
        j=0,\ldots,\left\lfloor \frac{t}{g}\right\rfloor
    \right\}.
\label{eq:historical_waypoints}
$
Let $\mathcal{F}_t$ denote the current frontier set. The candidate set is
defined as
$
    \mathcal{W}_t
    =
    \left(
        \mathcal{F}_t \cup \mathcal{H}_t
    \right).
\label{eq:candidate_waypoints}
$

\paragraph{Waypoint FOV gain.}
We use the residual exploration demand $\mathcal{R}_t(c)$ defined in
Eq.~\eqref{eq:residual_exploration} as the exploration value of cell $c$.
For a hypothetical observation pose $(\mathbf{x},\psi)$, let
$\widehat{\mathcal{V}}_t(\mathbf{x},\psi)$ denote the predicted set of
visible cells within the camera's horizontal FOV and effective sensing
range $r_{\mathrm{fov}}$. Visibility is estimated from the current map
by accounting for known obstacle occlusions. Occupied and invalid cells
are excluded, while unexplored cells retain their initialized residual
exploration demand.

We extend the distance-aware FOV confidence in
Eq.~\eqref{eq:fov_confidence} to this hypothetical pose:
\begin{equation}
\begin{aligned}
\widehat{q}_t(c\mid\mathbf{x},\psi)
={}&
\mathbb{I}\!\left[
    c\in\widehat{\mathcal{V}}_t(\mathbf{x},\psi)
\right]
\\
&\times
\exp\!\left(
    -\lambda\|\mathbf{p}(c)-\mathbf{x}\|_2
\right)
\\
&\times
\cos^2\!\left(
    \frac{\pi|\theta(c;\mathbf{x},\psi)|}
         {\theta_{\mathrm{fov}}}
\right).
\end{aligned}
\label{eq:hypothetical_fov_confidence}
\end{equation}

where $\theta(c;\mathbf{x},\psi)$ is the relative viewing angle of
cell $c$ from position $\mathbf{x}$ with heading $\psi$, computed
in the same way as in the previous section.

For each candidate waypoint $\mathbf{w}\in\mathcal{W}_t$, we evaluate
the observations that could be acquired after reaching it from four
headings:
$
    \Phi
    =
    \left\{
        0,\frac{\pi}{2},\pi,\frac{3\pi}{2}
    \right\}.
\label{eq:evaluation_headings}
$
The waypoint FOV gain is the sum of confidence-weighted exploration
values over these four views:
\begin{equation}
    G_t^{\mathrm{wp}}(\mathbf{w})
    =
    \sum_{\psi\in\Phi}
    \sum_{c\in\widehat{\mathcal{V}}_t(\mathbf{w},\psi)}
    \mathcal{R}_t(c)\,
    \widehat{q}_t(c\mid\mathbf{w},\psi).
\label{eq:waypoint_fov_gain}
\end{equation}

\paragraph{Path gain.}
In addition to the gain available at the destination, we estimate the gain that can be acquired while traveling toward it.
For each candidate $\mathbf{w}$, A* generates a collision-free path
on the current navigability map. Let
$\boldsymbol{\pi}_{t,\mathbf{w}}(s)$ denote the resulting piecewise-linear
path parameterized by arc length, with
$
    \boldsymbol{\pi}_{t,\mathbf{w}}(0)=\mathbf{p}_t,
    \quad
    \boldsymbol{\pi}_{t,\mathbf{w}}
    \bigl(\ell_t(\mathbf{w})\bigr)=\mathbf{w},
\label{eq:candidate_path}
$
where $\ell_t(\mathbf{w})$ is the total path length.
We sample intermediate observation positions at intervals equal to one
effective sensing range:
\begin{equation}
    \mathbf{x}_i
    =
    \boldsymbol{\pi}_{t,\mathbf{w}}(i\delta),
    \qquad
    \delta=r_{\mathrm{fov}},
    \qquad
    0<i\delta<\ell_t(\mathbf{w}).
\label{eq:path_sampling}
\end{equation}
Let $M_t(\mathbf{w})$ be the number of sampled positions and $\psi_i$
the local forward heading of the path at $\mathbf{x}_i$. 

For each intermediate sample, define
\begin{equation}
\begin{aligned}
    \mathcal{U}_i(\mathbf{w})
    &=
    \widehat{\mathcal{V}}_t(\mathbf{x}_i,\psi_i)
    \setminus
    \mathcal{B}_{i-1}(\mathbf{w}), \\
    \mathcal{B}_i(\mathbf{w})
    &=
    \mathcal{B}_{i-1}(\mathbf{w})
    \cup
    \widehat{\mathcal{V}}_t(\mathbf{x}_i,\psi_i).
\end{aligned}
\label{eq:nonredundant_path_coverage}
\end{equation}
The path gain is then
\begin{equation}
    G_t^{\mathrm{path}}(\mathbf{w})
    =
    \sum_{i=1}^{M_t(\mathbf{w})}
    \sum_{c\in\mathcal{U}_i(\mathbf{w})}
    \mathcal{R}_t(c)\,
    \widehat{q}_t(c\mid\mathbf{x}_i,\psi_i).
\label{eq:path_exploration_gain}
\end{equation}
This formulation rewards additional exploration opportunities along
the route while preventing repeated contributions from overlapping
path FOVs. If no intermediate sample exists, the path gain is zero.

\paragraph{Path weight and waypoint selection.}
To account for travel cost, we assign each candidate a distance-based
path weight:
$
    W_t^{\mathrm{dist}}(\mathbf{w})
    =
    \exp\left(
        -\eta\,\ell_t(\mathbf{w})
    \right),
    \quad
    \eta>0,
\label{eq:distance_path_weight}
$

where $\eta$ controls how rapidly the weight decreases with path
length.
The final candidate score combines the three components:
\begin{equation}
\begin{aligned}
    J_t(\mathbf{w})
    ={}&
    \omega_{\mathrm{wp}}\,
    G_t^{\mathrm{wp}}(\mathbf{w})
    +
    \omega_{\mathrm{path}}\,
    G_t^{\mathrm{path}}(\mathbf{w}) \\
    &+
    \omega_{\mathrm{dist}}\,
    W_t^{\mathrm{dist}}(\mathbf{w}),
\end{aligned}
\label{eq:revisit_aware_score}
\end{equation}
where
$\omega_{\mathrm{wp}},\omega_{\mathrm{path}},
\omega_{\mathrm{dist}}\geq 0$
control the relative contributions of destination gain, en-route gain,
and travel efficiency, respectively.
The next navigation waypoint is selected as
\begin{equation}
    \mathbf{w}_t^{*}
    =
    \operatorname*{arg\,max}_{\mathbf{w}\in\mathcal{W}_t}
    J_t(\mathbf{w}).
\label{eq:waypoint_selection}
\end{equation}

\subsection{Active Viewpoint Generation Policy}
\label{sec:active_viewpoint_generation}

After selecting the navigation waypoint $\mathbf{w}_t^*$, we use
A* to generate a collision-free path from the current position
$\mathbf{p}_t$. Following the path-sampling procedure in the
previous section, we obtain $k$ intermediate positions:
$
    \mathcal{X}_t
    =
    \{\mathbf{x}_1,\ldots,\mathbf{x}_k\}.
\label{eq:active_path_positions}
$

For each sampled position $\mathbf{x}_i$, we directly reuse the
waypoint FOV gain $G_t^{\mathrm{wp}}(\mathbf{x}_i)$ defined in
Eq.~\eqref{eq:waypoint_fov_gain}.

We select the $m$ positions with the highest gains as candidate
locations for active observation:
$
    \mathcal{I}_t
    =
    \operatorname{TopM}_{i\in\{1,\ldots,k\}}
    G_t^{\mathrm{wp}}(\mathbf{x}_i),
\label{eq:active_position_selection}
$
where $\operatorname{TopM}$ returns the indices of the $m$
highest-scoring positions. the rotation
sequence is determined by the gain--cost optimization below.

\paragraph{Overlap-aware observation gain.}
Before active rotation, the current forward observation is incorporated
into the real spatial exploration map. At every planning iteration,
the latest real score map and observation counts initialize a
temporary prediction state:
$
    \widetilde{\mathsf{M}}_i^{(0)}
    =
    \left(
        \mathcal{S}_{\mathrm{cur}},
        n_{\mathrm{cur}}
    \right).
\label{eq:rotation_prediction_initialization}
$

For each candidate sequence, we simulate an observation after every
rotation action:
\begin{equation}
    \widetilde{\mathsf{M}}_i^{(r)}
    =
    \widehat{\mathcal{U}}_{\bar{\gamma}}
    \left(
        \widetilde{\mathsf{M}}_i^{(r-1)};
        \mathbf{x}_i,\psi_i^{(r)}
    \right).
\label{eq:predicted_rotation_map_update}
\end{equation}
The prediction operator
$\widehat{\mathcal{U}}_{\bar{\gamma}}$ applies the observation-count
and spatial-score updates in
Eqs.~\eqref{eq:observation_count} and~\eqref{eq:sesm_update},
using the predicted visibility set and FOV confidence at the
hypothetical pose.

Because segmentation masks for unobserved views are unavailable,
prediction uses a fixed mask-support prior
$\bar{\gamma}\in(0,1]$ for visible cells. Actual observations instead
use their measured segmentation weights. All hypothetical updates
are applied only to temporary map copies.

Let $\widetilde{\mathcal{S}}_i^{(r)}$ be the score map contained in
$\widetilde{\mathsf{M}}_i^{(r)}$. Its residual exploration demand is
\begin{equation}
    \widetilde{\mathcal{R}}_i^{(r)}(c)
    =
    \frac{
        C_{\max}-\widetilde{\mathcal{S}}_i^{(r)}(c)
    }{
        C_{\max}-1
    }.
\label{eq:predicted_rotation_residual}
\end{equation}

The marginal gain of the $r$-th observation is defined as the
predicted reduction in residual exploration demand:
\begin{equation}
    \Delta G_i^{(r)}
    =
    \sum_c
    \left[
        \widetilde{\mathcal{R}}_i^{(r-1)}(c)
        -
        \widetilde{\mathcal{R}}_i^{(r)}(c)
    \right].
\label{eq:rotation_marginal_gain}
\end{equation}
FOV confidence is already incorporated into the map update and is
therefore not multiplied into this gain a second time.

The cumulative gain of a sequence is
\begin{equation}
\begin{aligned}
    G_i(\mathbf{a})
    &=
    \sum_{r=1}^{L}\Delta G_i^{(r)}\\
    &=
    \sum_c
    \left[
        \widetilde{\mathcal{R}}_i^{(0)}(c)
        -
        \widetilde{\mathcal{R}}_i^{(L)}(c)
    \right].
\end{aligned}
\label{eq:rotation_cumulative_gain}
\end{equation}
Observations acquired during return rotations are included in the
same manner. Thus, the objective measures the net predicted
improvement over the complete sequence.

\paragraph{Gain--cost optimization and execution.}
The preferred rotation sequence is
\begin{equation}
    \mathbf{a}_i^*
    =
    \operatorname*{arg\,max}_{
        \mathbf{a}\in\mathcal{A}_i(B_i)
    }
    \left[
        G_i(\mathbf{a})
        -
        C_{\mathrm{rot}}(\mathbf{a})
    \right],
\label{eq:active_rotation_optimization}
\end{equation}

%% file: sec/4_experiment.tex
\section{Experimental Results}
\subsection{Experimental Setup}

\begin{table*}[t]
    \centering
    \caption{Comparison of SpatialNav and other ZSON methods on the HM3D and MP3D datasets.}
    \label{tab:comparison}
    \setlength{\tabcolsep}{7pt}
    \begin{tabular}{l c cc cc}
        \toprule
        \multirow{2}{*}{Method}
        & \multirow{2}{*}{Venue}
        & \multicolumn{2}{c}{HM3D}
        & \multicolumn{2}{c}{MP3D} \\
        \cmidrule(lr){3-4} \cmidrule(lr){5-6}
        & & SR$\uparrow$ & SPL$\uparrow$
          & SR$\uparrow$ & SPL$\uparrow$ \\
        \midrule
        ZSON~\cite{embeddings}
        & NeurIPS'22 & 25.5 & 12.6 & 15.3 & 4.8 \\
        ESC~\cite{Esc}
        & ICML'23 & 39.2 & 22.3 & 28.7 & 14.2 \\
        L3MVN~\cite{L3mvn}
        & IROS'23 & 50.4 & 23.1 & 34.9 & 14.5 \\
        PSL~\cite{PSL}
        & ECCV'24 & 42.4 & 19.2 & 18.9 & 6.9 \\
        VLFM~\cite{Vlfm}
        & ICRA'24 & 52.5 & 30.4 & 36.4 & 17.5 \\
        OpenFMNav~\cite{Openfmnav}
        & NAACL'24 & 52.5 & 24.1 & 37.2 & 15.7 \\
        SG-NAV~\cite{Sg-nav}
        & NeurIPS'24 & 54.0 & 24.9 & 40.2 & 16.0 \\
        BeliefMapNav~\cite{Beliefmapnav}
        & NeurIPS'25 & 61.4 & 30.6 & 37.3 & 17.6 \\
        ASCENT~\cite{Stairway}
        & RAL'26 & 65.4 & 33.5 & 44.5 & 15.5 \\
        \midrule
        \textbf{SpatialNav}
        & \textbf{ours}
        & \textbf{70.1} & \textbf{36.2}
        & \textbf{48.9} & \textbf{18.1} \\
        \bottomrule
    \end{tabular}
\end{table*}

\begin{table*}[!t]
    \centering
    \caption{Ablation of active viewpoint generation.
    SR and SPL are reported in percentages.
    Scan turns denote the mean number of additional
    $30^\circ$ rotation actions for active observation.}
    \label{tab:ablation_viewpoint}

    \setlength{\tabcolsep}{6pt}
    \renewcommand{\arraystretch}{1.1}

    \resizebox{0.6\textwidth}{!}{%
        \begin{tabular}{@{}lcccccc@{}}
            \toprule
            \multirow{2}{*}{Variant}
            & \multicolumn{3}{c}{HM3D}
            & \multicolumn{3}{c}{MP3D} \\
            \cmidrule(lr){2-4}
            \cmidrule(lr){5-7}
            & SR$\uparrow$
            & SPL$\uparrow$
            & Scan turns$\downarrow$
            & SR$\uparrow$
            & SPL$\uparrow$
            & Scan turns$\downarrow$ \\
            \midrule
            w/o active scans
            & 61.8 & 30.9 & -- & 37.2 & 16.3 & -- \\
            w/o overlap modeling
            & 68.4 & 34.6 & 63.2 & 43.8 & 17.6 & 75.3 \\
            w/o rotation cost
            & 56.7 & 28.3 & 148.5 & 29.1 & 13.9 & 177.2 \\
            \midrule
            \textbf{Full SpatialNav}
            & \textbf{70.1}
            & \textbf{36.2}
            & \textbf{66.5}
            & \textbf{48.9}
            & \textbf{18.1}
            & \textbf{89.3} \\
            \bottomrule
        \end{tabular}%
    }
\end{table*}

\textbf{Datasets}. We utilize the HM3D\cite{HM3D} and MP3D\cite{MP3D} datasets under the standard Object Goal Navigation (OGN) benchmark. The HM3D validation split consists of 2000 episodes across 20 scenes, encompassing 6 object categories. Similarly, the MP3D validation set contains 2195 episodes spanning 11 scenes and 21 categories.

\noindent \textbf{Evaluation Metrics}.
To comprehensively evaluate all methods, we employ two standard metrics: Success Rate (SR) and Success weighted by inverse Path Length (SPL). While SR captures the binary outcome of task completion, SPL quantifies the agent's navigational efficiency by comparing its trajectory against the shortest optimal path, assigning a score of zero to unsuccessful episodes.

\noindent \textbf{Experimental Details}. We employ YOLO-v7~\cite{yolov7} for target detection and
Mobile-SAM~\cite{zhang2023faster} for segmentation.
All experiments run on a single NVIDIA RTX 3060 GPU.
RGB-D observations have a resolution of $640\times480$
and a horizontal FOV of $79^\circ$. Each episode allows
500 actions, with a forward step of $0.25\,\mathrm{m}$
and a rotation increment of $30^\circ$.

The spatial map uses a resolution of $0.05\,\mathrm{m}$,
with $\mathcal{S}_0(c)=1$, $n_0(c)=0$, and $C_{\max}=5$.
We set $\lambda=0.5\,\mathrm{m}^{-1}$, $\alpha=0.5$,
and $\beta=0.2$. Historical waypoints are recorded every
$g=10$ steps. The sensing range and path-sampling interval
are both $3\,\mathrm{m}$.
For waypoint selection, we use
$\eta=0.1\,\mathrm{m}^{-1}$,
$\omega_{\mathrm{wp}}=5\times10^{-4}$,
$\omega_{\mathrm{path}}=3\times10^{-4}$, and
$\omega_{\mathrm{dist}}=0.2$.
These weights account for the different scales of
the raw gain sums and distance weight.

For active observation, we select the top
$m=\min(3,k)$ sampled positions using the four-heading
waypoint gain and set $\bar{\gamma}=0.1$.
Each position permits up to 12 rotation actions,
including the return to the original heading.
The rotation cost is $C_{\mathrm{rot}}(\mathbf{a})=25L$,
where $L$ counts all rotation actions.

\noindent \textbf{Baselines.}
We group the compared methods into three categories
according to their main design focus.
(1) \textit{Representation learning:}
ZSON~\cite{embeddings} transfers image-goal navigation
to object goals through multimodal embeddings, while
PSL~\cite{PSL} strengthens semantic understanding through
prioritized semantic learning.
(2) \textit{Semantic-guided exploration:}
ESC~\cite{Esc} incorporates soft commonsense constraints,
and L3MVN~\cite{L3mvn} uses language-model knowledge
to select frontiers. VLFM~\cite{Vlfm} builds
language-grounded value maps, while
OpenFMNav~\cite{Openfmnav} combines foundation-model
reasoning with semantic score maps for open-set navigation.
(3) \textit{Structured spatial reasoning:}
SG-NAV~\cite{Sg-nav} uses online 3D scene graphs for
LLM reasoning, and BeliefMapNav~\cite{Beliefmapnav}
integrates 3D voxel belief maps with sequential path
planning. ASCENT~\cite{Stairway} addresses multi-floor
navigation through floor-aware mapping and
LLM-driven coarse-to-fine exploration.

\subsection{Comparison with SOTA}
As shown in Table~\ref{tab:comparison}, SpatialNav achieves
the highest SR and SPL among the compared methods on both
datasets. On HM3D, our method achieves $70.1\%$ SR and
$36.2\%$ SPL, surpassing ASCENT~\cite{Stairway} by 4.7
and 2.7 percentage points, respectively. On MP3D,
SpatialNav achieves $48.9\%$ SR and $18.1\%$ SPL,
improving SR over ASCENT~\cite{Stairway} by 4.4 percentage
points and SPL over BeliefMapNav~\cite{Beliefmapnav},
the strongest baseline in this metric, by 0.5 percentage
points.

\subsection{Ablation Studies}
\label{sec:ablation}

\noindent \textbf{Spatial Observation Modeling.}
Table~\ref{tab:ablation_map} compares the full SESM with
a binary visibility map and a frequency-only map
($\alpha=0$).
Compared with binary visibility, SESM improves SR by
21.9 and 17.8 percentage points on HM3D and MP3D,
respectively.
It also outperforms the frequency-only map by 13.9 and
10.4 percentage points in SR and SPL on HM3D, and by
13.6 and 3.9 points on MP3D.
These results support modeling observation quality
beyond whether or how often a region has been observed.

\noindent \textbf{Revisit-Aware Waypoint Selection.}
Table~\ref{tab:ablation_revisit} examines historical
waypoints and path gain.
Removing historical waypoints restricts candidates to
frontiers and reduces SR by 7.9 and 12.1 percentage points
on HM3D and MP3D, respectively.
Disabling path gain ($\omega_{\mathrm{path}}=0$) decreases
SR by 6.6 and 11.5 points.
Removing both further reduces SR/SPL to
$58.6\%/30.1\%$ on HM3D and $35.3\%/15.2\%$ on MP3D.
These results demonstrate the complementary benefits
of revisiting insufficiently observed regions and
considering exploration opportunities along the route.

\noindent \textbf{Active Viewpoint Generation.}
As shown in Table~\ref{tab:ablation_viewpoint},
disabling active scans reduces SR by 8.3 and 11.7
percentage points on HM3D and MP3D, respectively.
Accounting for overlap between predicted views improves
SR by 1.7 and 5.1 points over independent view scoring,
although it uses more scan turns.
Removing the rotation-cost penalty increases the mean
number of scan turns from 66.5 to 148.5 on HM3D and
from 89.3 to 177.2 on MP3D, while reducing SR to
$56.7\%$ and $29.1\%$, respectively.
These results support jointly considering sequential
observation gain and rotation cost to balance
navigation success against observation overhead.

\begin{table}[t]
    \centering
    \caption{Ablation of spatial observation modeling.
    SR and SPL are reported in percentages.}
    \label{tab:ablation_map}
    \setlength{\tabcolsep}{4pt}
    \renewcommand{\arraystretch}{1.1}
    \resizebox{\columnwidth}{!}{%
        \begin{tabular}{@{}lcccc@{}}
            \toprule
            \multirow{2}{*}{Map representation}
            & \multicolumn{2}{c}{HM3D}
            & \multicolumn{2}{c}{MP3D} \\
            \cmidrule(lr){2-3} \cmidrule(lr){4-5}
            & SR$\uparrow$ & SPL$\uparrow$
            & SR$\uparrow$ & SPL$\uparrow$ \\
            \midrule
            Binary visibility map
            & 48.2 & 31.3 & 31.1 & 11.2 \\
            Frequency-only map ($\alpha=0$)
            & 56.2 & 25.8 & 35.3 & 14.2 \\
            \midrule
            \textbf{Full SESM}
            & 70.1 & 36.2 & 48.9 & 18.1 \\
            \bottomrule
        \end{tabular}%
    }
\end{table}

\begin{table}[t]
    \centering
    \caption{Ablation of historical waypoints and path gain
    in waypoint selection.
    SR and SPL are reported in percentages.}
    \label{tab:ablation_revisit}
    \setlength{\tabcolsep}{4pt}
    \renewcommand{\arraystretch}{1.1}
    \resizebox{\columnwidth}{!}{%
        \begin{tabular}{@{}lcccc@{}}
            \toprule
            \multirow{2}{*}{Variant}
            & \multicolumn{2}{c}{HM3D}
            & \multicolumn{2}{c}{MP3D} \\
            \cmidrule(lr){2-3} \cmidrule(lr){4-5}
            & SR$\uparrow$ & SPL$\uparrow$
            & SR$\uparrow$ & SPL$\uparrow$ \\
            \midrule
            w/o historical waypoints
            & 62.2 & 31.5 & 36.8 & 15.7 \\
            w/o path gain
            & 63.5 & 32.2 & 37.4 & 16.1 \\
            w/o both
            & 58.6 & 30.1 & 35.3 & 15.2 \\
            \midrule
            \textbf{Full SpatialNav}
            & 70.1 & 36.2 & 48.9 & 18.1 \\
            \bottomrule
        \end{tabular}%
    }
\end{table}

\begin{figure}[h]
    \centering
    \includegraphics[width=\columnwidth]{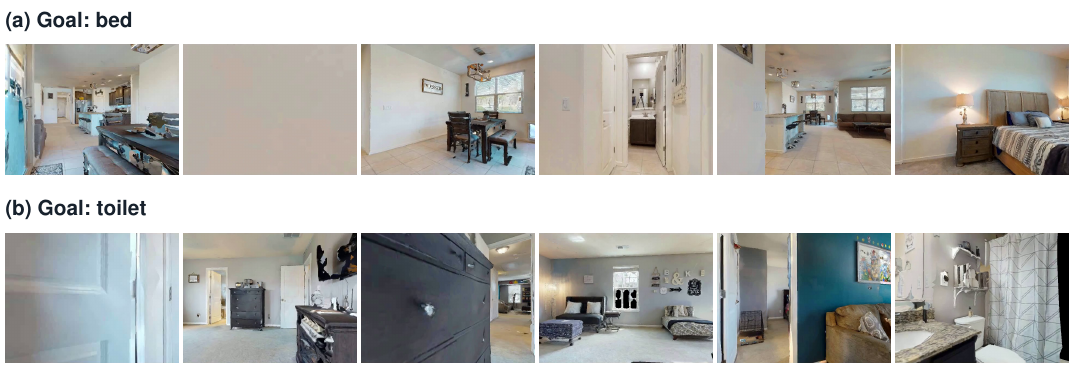}
     \caption{Qualitative examples of SpatialNav for object-goal navigation. Each row presents six uniformly sampled first-person observations from a successful navigation episode targeting (a) a bed or (b) a toilet. Frames are arranged chronologically from left to right, showing the agent’s exploration and eventual arrival near the target object.}
    \label{fig:qualitative_sim}
\end{figure}

\begin{figure}[h]
    \centering
    \includegraphics[width=\columnwidth]{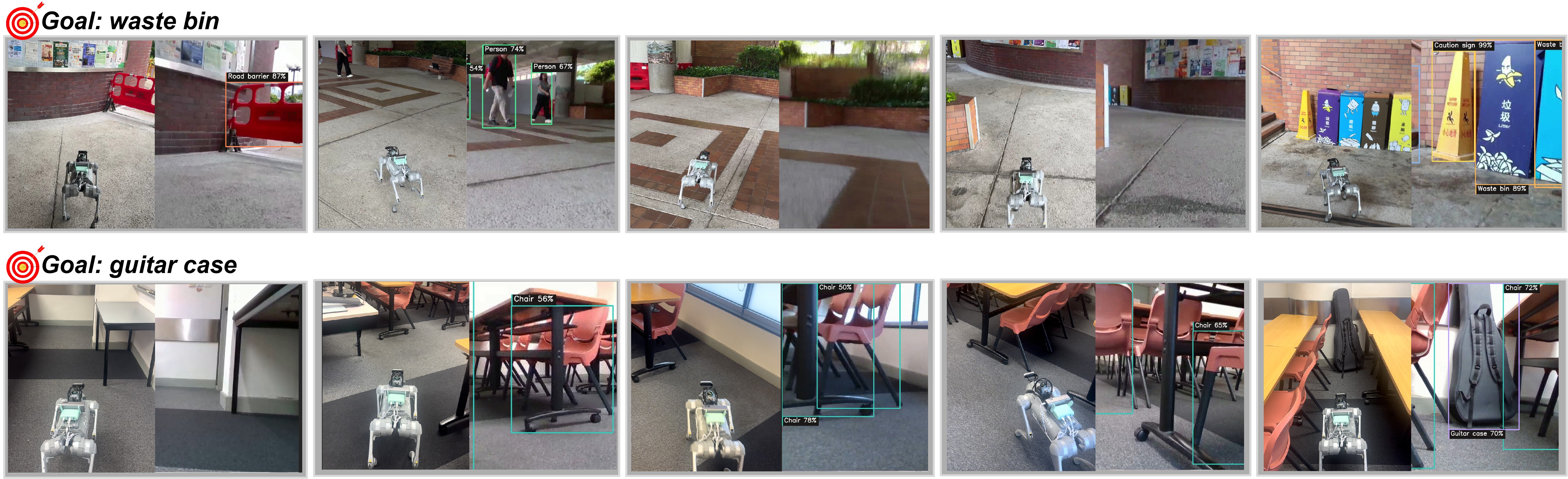}
    \caption{
    Real-world deployment of SpatialNav on a Unitree Go2
    quadruped robot.
    }
    \label{fig:qualitative_real}
\end{figure}

\subsection{Qualitative Analysis}
To further validate the effectiveness of our SpatialNav, we conduct comprehensive experiments in a simulated environment (Fig.~\ref{fig:qualitative_sim}). Real-world deployment on the Unitree Go2 (Fig.~\ref{fig:qualitative_real}) further demonstrates the effectiveness of our method in sim-to-real transfer. For more experiments, please refer to the videos in our supplementary materials.

%% file: sec/5_conclusion.tex
\section{Conclusion}
We presented SpatialNav, a spatially grounded framework for zero-shot object navigation that integrates revisit-aware exploration and active viewpoint generation. Its Spatial Exploration Score Map represents how sufficiently regions have been observed and guides waypoint selection across unexplored and previously observed areas, without additional VLM or LLM calls for exploration decisions. By balancing expected spatial information gain against observation cost, the active viewpoint generation policy determines when and in which direction to look during navigation, enabling the agent to acquire informative views along its trajectory. Experiments on HM3D and MP3D demonstrate state-of-the-art performance, while ablation studies validate the contribution of both components. Deployment on a Unitree Go2 quadruped robot further demonstrates the framework’s transferability to real-world object navigation.

\section*{LLM Usage Statement}
We used OpenAI Codex to assist with revising the language of the manuscript, The authors retain full responsibility for reviewing and revising all AI-assisted content, and ensuring the accuracy, originality, and integrity of the submitted work.